\documentclass[10pt,twocolumn,letterpaper]{article}
\usepackage{cvpr}

\usepackage{amsmath,amsfonts,bm}

\def\eqref#1{equation~\ref{#1}}

\def\1{\bm{1}}

\DeclareMathAlphabet{\mathsfit}{\encodingdefault}{\sfdefault}{m}{sl}
\SetMathAlphabet{\mathsfit}{bold}{\encodingdefault}{\sfdefault}{bx}{n}

\usepackage{url}
\usepackage{booktabs}
\usepackage{longtable}
\usepackage{graphicx}
\usepackage{amsmath,amssymb}
\usepackage{multirow}
\usepackage{xcolor}
\usepackage{colortbl}
\usepackage{subcaption}
\usepackage{enumitem}
\usepackage{array}
\usepackage{balance}
\usepackage{afterpage}

\usepackage{xspace}
\newcommand{\datasetname}{\textsc{SARFact}\xspace}

\definecolor{cvprblue}{rgb}{0.21,0.49,0.74}
\usepackage[pagebackref,breaklinks,colorlinks,allcolors=cvprblue]{hyperref}
\def\confName{Technical Report}
\def\confYear{2026}
\title{SARFACT: Benchmarking Task Answers and Visual Evidence for SAR Vision--Language Understanding}
\author{
{\small Fengyun Wang$^{1}$ \quad Zichen Tian$^{1}$ \quad Jinhui Tang$^{2}$ \quad
Yun Liang$^{3}$ \quad Qingshan Liu$^{4}$ \quad Qianru Sun$^{1}$}\\
{\small $^{1}$Singapore Management University \quad $^{2}$Nanjing Forestry University}\\
{\small $^{3}$South China Agricultural University \quad
$^{4}$Nanjing University of Posts and Telecommunications}
}

\makeatletter
\g@addto@macro\@maketitle{\begin{minipage}{\textwidth}
  \centering
  \includegraphics[width=\textwidth,trim=7.00bp 0bp 7.49bp 0bp,clip]{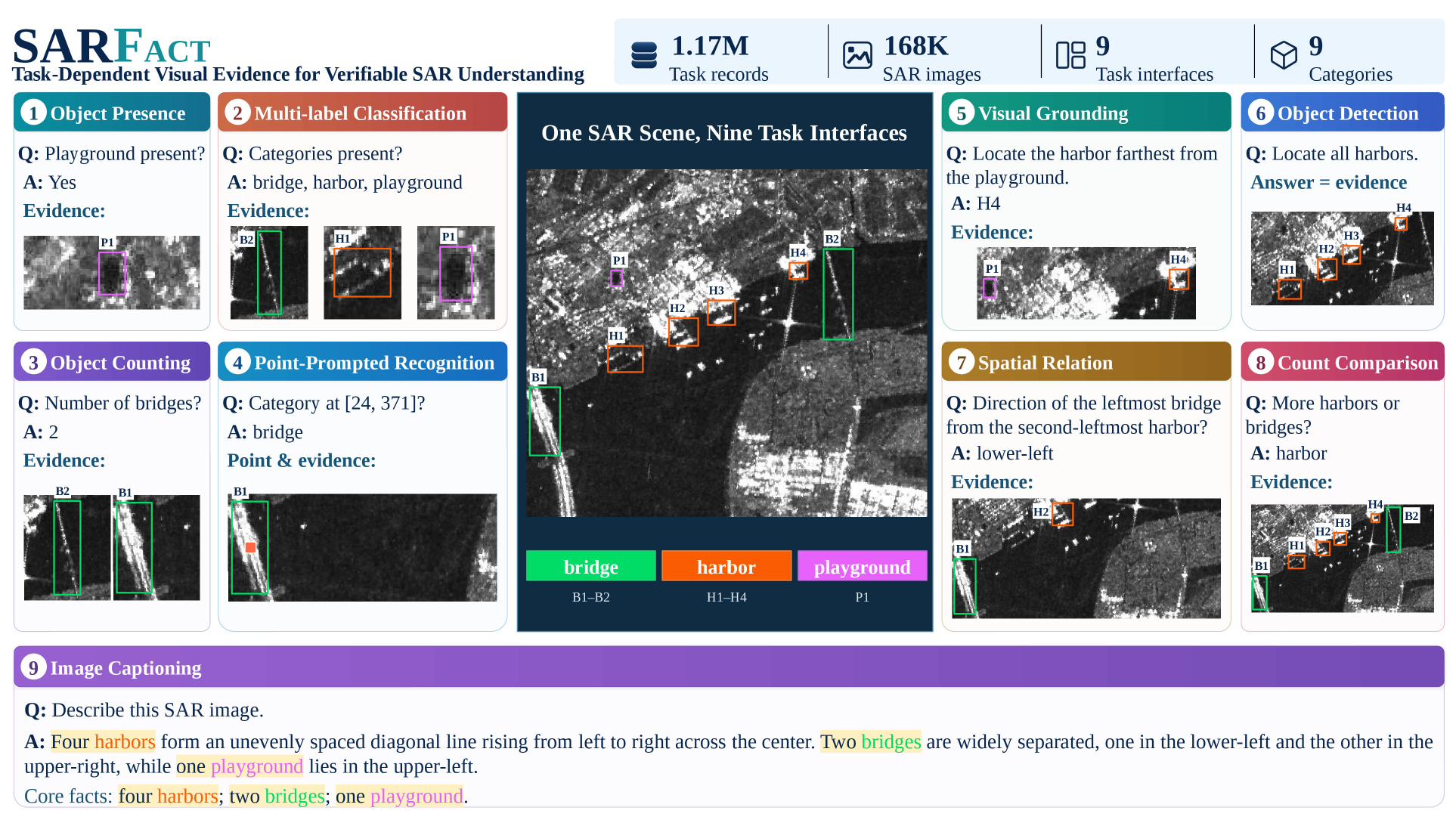}
  \captionof{figure}{\textbf{Overview of \datasetname{}.} \datasetname{} is a benchmark for evaluating SAR task answers together with their supporting object evidence.
  Evidence requirements depend on the task: any one matching object supports positive Object Presence, whereas Spatial Relation requires both queried objects.
  For Image Captioning, the highlighted Core Facts identify the object categories and counts expressed in the description.}
  \label{fig:teaser}
\end{minipage}\par
}
\makeatother

\begin{document}
\maketitle
\begin{abstract}
Evaluating SAR vision--language models only by the correctness of their task outputs leaves a verification gap: a model may produce the expected answer without identifying the visual support needed to inspect it. We introduce \datasetname{}, a large-scale object-centric SAR vision--language dataset and benchmark that preserves each task's native Task Answer and defines task-specific Visual Evidence: the localized object support needed to inspect the answer. Built from 168K SAR images and 754K foreground objects, \datasetname{} contains 1.17M examples across nine task interfaces. Task Answers and Visual Evidence are derived from shared localized object facts, with leakage-aware splits and task-specific controls supporting reliable evaluation. Across six public VLMs, zero-shot performance is limited: correct Answers often lack complete Evidence, and captions rarely state the expected object facts. Supervised baselines show that Answer learning improves task performance. Using detector outputs as candidate Evidence reveals a further challenge: localization alone is insufficient; correct Evidence also requires understanding the query to identify the relevant objects. \datasetname{} enables direct study of models whose outputs are both task-correct and visually supported. The project page is available at \url{https://sar-fact.github.io}.
\end{abstract}

\section{Introduction}

Synthetic aperture radar (SAR) provides day-and-night, weather-resilient observations, but interpreting its backscatter patterns often requires domain expertise. Vision--language models offer a natural-language interface for querying objects and their relationships in SAR scenes. Recent benchmarks cover captioning, question answering, counting, and localization; their evaluation centers on the requested Task Answer, such as a category, count, or location~\citep{sarlang2025,sarchat2025}. To make the visual basis of such answers assessable, we consider two complementary requirements.

\noindent\textit{1) The object facts required to establish an answer should be explicit and evaluable.} In the Count Comparison example in Figure~\ref{fig:teaser}, the Answer ``harbor'' states which category is more numerous but does not identify the instances behind either count. The accompanying boxes expose both object sets, allowing the Answer and its object support to be evaluated separately and jointly. We refer to this task-required object support as Visual Evidence.

\noindent\textit{2) What constitutes Visual Evidence depends on the query.} Object locations alone do not determine which instances support an Answer; the query defines their relevance, roles, and required completeness. For example, any matching object can support positive Object Presence, whereas Spatial Relation requires both queried objects. In the Visual Grounding example in Figure~\ref{fig:teaser}, H4 is the Answer, while the reference object P1 is additionally required to inspect the queried relation.

In this work, we introduce \datasetname{}, a dataset and benchmark that links task answers to the object evidence required by each query. It contains 1.17M examples across nine task interfaces: 8 structured tasks and the free-form Image Captioning task. Each structured example pairs a Task Answer with query-defined Visual Evidence; in Object Detection, the localization output serves both roles. Image Captioning describes the scene as a whole, so its category and count statements are evaluated as Core Facts rather than localized as Visual Evidence. Three properties of \datasetname{} support this task design:

\noindent\textit{1) All tasks are grounded in a shared, consistent set of localized object facts.} We unify category vocabularies and object geometries across source datasets, use source-specific annotation scopes to distinguish certified absence from missing labels, and resolve duplicate or conflicting annotations. These shared facts define Task Answers and, where required, Visual Evidence.

\noindent\textit{2) The evaluation splits retain diverse cases while limiting distributional shortcuts and cross-split leakage.} Selection limits the share of examples associated with frequent categories, scene compositions, and answer patterns while preserving rare and difficult cases; images linked by shared visual content are assigned together to one split.

\noindent\textit{3) Structured records undergo full-corpus programmatic checks, while caption references receive dedicated quality control.} Programmatic checks verify task validity, Answer correctness, Evidence completeness, and cross-task consistency; caption references undergo fact-constrained generation, human audit, and model-assisted refinement.

Experiments on \datasetname{} reveal two main findings. 1) Across six general-purpose and remote-sensing VLMs, zero-shot performance is limited for both Task Answers and Visual Evidence: correct Answers often lack complete Evidence, and free-form captions rarely contain the expected object facts. 2) Supervision substantially improves Task Answers, but producing correct Visual Evidence remains constrained by both object localization and query-conditioned selection. Detector-assisted experiments make this distinction explicit: localized candidates do not guarantee that the objects required by the query are selected.

Our contributions are threefold:

\begin{enumerate}[label=\arabic*),leftmargin=1.4em,itemsep=2pt,topsep=2pt]
  \item \textbf{A large-scale SAR vision--language benchmark for Task Answers and Visual Evidence.} \datasetname{} contains 1.17M examples across nine task interfaces, built from 168K SAR images and 754K localized foreground objects using shared object facts, relation-aware split reconstruction, and task-specific construction controls.
  \item \textbf{A task-dependent formulation of Visual Evidence.} \datasetname{} defines the localized support required by each task from shared object facts, including valid witnesses, complete object sets, and objects with specific roles, while preserving the native Task Answer.
  \item \textbf{An empirical study of verifiable SAR understanding.} Experiments establish zero-shot baselines for six public VLMs and study two approaches to Evidence learning: direct Answer--Evidence generation and detector-assisted Evidence selection. These results provide reference points for future methods that jointly improve Task Answers and their object support.
\end{enumerate}

\begin{figure*}[!t]
  \centering
  \includegraphics[width=\textwidth]{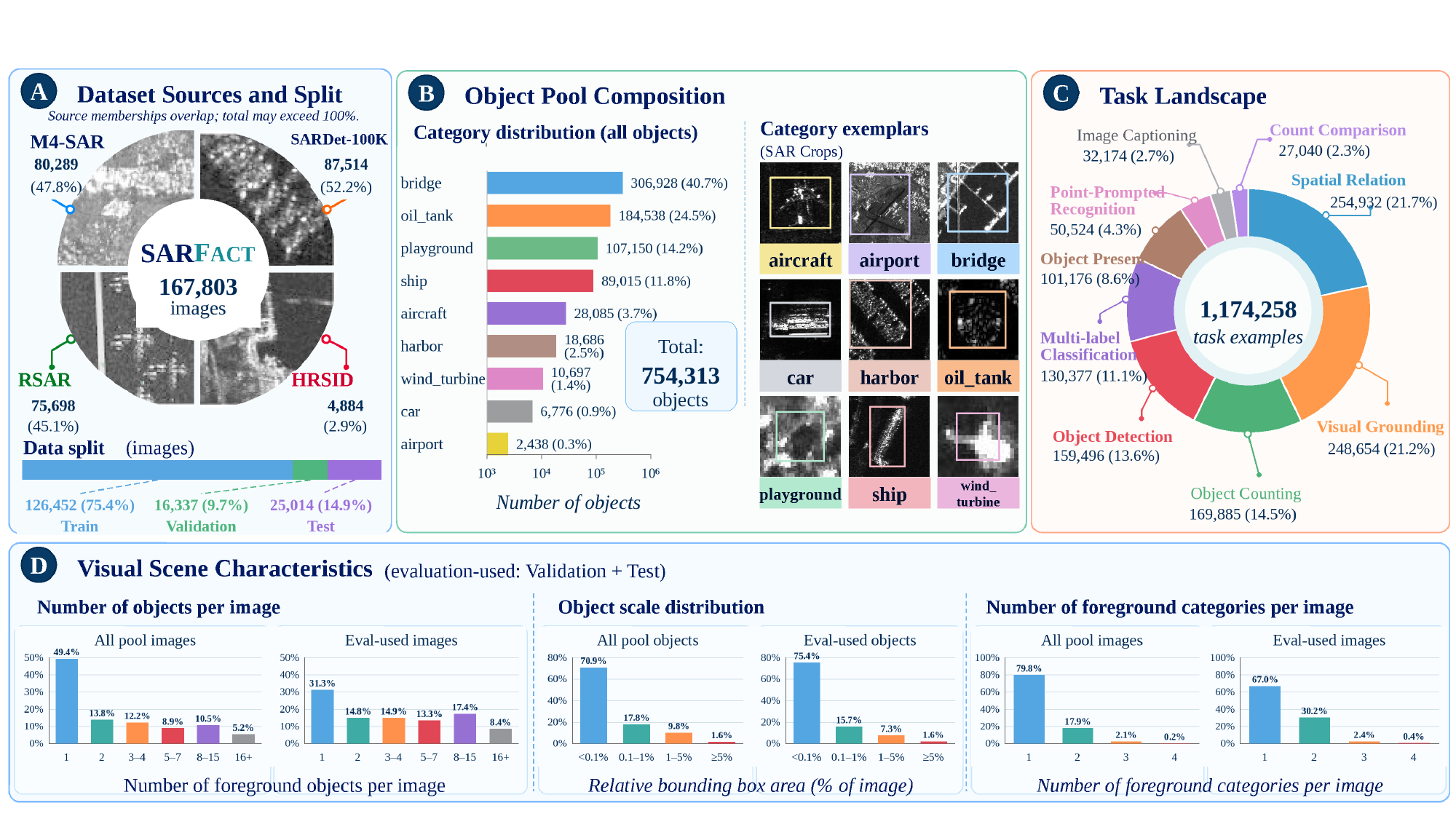}
  \caption{\textbf{Dataset composition and characteristics of \datasetname{}.} \datasetname{} unifies four source datasets into a shared object pool for nine task interfaces; its evaluation data span diverse scene densities, target scales, and category compositions.}
  \label{fig:dataset-overview}
\end{figure*}

\section{Related Work}
\label{sec:related}

\subsection{SAR Vision--Language Datasets and Benchmarks}

Existing SAR vision--language datasets primarily expand semantic coverage. SAR-TEXT supports retrieval,
captioning, and downstream VQA, while SARLANG-1M provides captions and multi-task questions across diverse
imagery~\citep{he2025sartext,sarlang2025}. SAREval evaluates SAR perception, reasoning, and
robustness~\citep{sareval2026}.

SARLANG treats counting as a numerical Answer, whereas SARChat-Bench-2M also serializes instance
coordinates and evaluates localization-oriented tasks~\citep{sarlang2025,sarchat2025}. This makes localized
objects explicit for selected SAR tasks. \datasetname{} extends this direction to a common task-dependent
Evidence formulation across heterogeneous interfaces: each query determines the required object coverage and
roles, and the benchmark reports Answer, Evidence, and Joint correctness.

\subsection{Grounded Datasets and Evidence-Aware Evaluation}

Natural-image VQA benchmarks connect answers to spatial support in different ways.
VizWiz-VQA-Grounding annotates answer-supporting regions for questions from people with visual
impairments~\citep{chen2022vizwizgrounding}. GQA derives question-relevant regions from scene graphs, but its
grounding metric evaluates model attention rather than an explicit Evidence output~\citep{hudson2019gqa}.
CRIC instead scores predicted object grounding jointly with the answer~\citep{gao2023cric}.

Remote-sensing benchmarks use different spatial support units. Chessboard links answers to
question-relevant image cells~\citep{tosato2025checkmate}, while TerraScope-Bench evaluates geospatial answers
alongside segmentation masks, including for SAR inputs~\citep{shu2026terrascope}. Other work grounds reasoning
traces rather than only final answers: VRT aligns intermediate and final objects with masks~\citep{yuan2025vrt},
and VG-CoT links reasoning steps to bounding boxes~\citep{lim2026vgcot}.

Region-aware VLMs provide a complementary modeling direction. Ferret represents points, boxes, and
free-form regions within a referring-and-grounding interface~\citep{you2024ferret}, while RegionGPT learns
region-level descriptions, recognition, and reasoning~\citep{guo2024regiongpt}. These methods show how localized
regions can enter a language model. In our detector-assisted setting, the VLM selects from detector proposals to
satisfy query-specific Evidence requirements.

These studies establish the value of evaluating spatial support alongside an answer. The central
multi-task design question is which objects constitute sufficient support for each query. \datasetname{}
addresses this question through query-dependent Evidence contracts for seven structured SAR tasks, while
Object Detection is the special case in which the localization Answer itself supplies the object support.
The contracts specify a valid witness, a complete instance set, or role-specific objects, and the benchmark
evaluates Answer, Evidence, and Joint correctness accordingly.

\section{The \datasetname{} Dataset}
\label{sec:dataset}

\subsection{Dataset Overview and Comparison}
\label{sec:dataset-overall}

\begin{table*}[!t]
\centering
\footnotesize
\setlength{\tabcolsep}{4pt}
\renewcommand{\arraystretch}{1.15}
\caption{Task Answers and Evidence requirements for the nine task interfaces in \datasetname{}.}
\label{tab:task-definition}
\begin{tabular}{@{}>{\raggedright\arraybackslash}p{\dimexpr0.28\textwidth-5.333pt\relax}
                  >{\raggedright\arraybackslash}p{\dimexpr0.32\textwidth-5.333pt\relax}
                  >{\raggedright\arraybackslash}p{\dimexpr0.40\textwidth-5.334pt\relax}@{}}
\toprule
Task & Task Answer & Visual Evidence \\
\midrule
Object Detection (Det.) & All queried-category boxes & \cellcolor{black!7}Not required: same as Detection Answer \\
\addlinespace
Object Presence (Pres.) & Yes / No & Yes: one valid witness box; No: no positive box \\
\addlinespace
Multi-label\newline Classification (ML-Cls.) & All supported present categories & One valid witness box per ground-truth positive category \\
\addlinespace
Object Counting (Cnt.) & Integer count & All counted-object boxes; none if zero \\
\addlinespace
Point-Prompted\newline Recognition (PPR) & Target category & Target box \\
\addlinespace
Spatial Relation (SR) & 8-way relative direction & Ordered subject/reference boxes \\
\addlinespace
Count Comparison (CC) & Category with the larger count, or \texttt{equal} & All boxes for both categories with first/second roles \\
\addlinespace
Visual Grounding (VG) & Target box & Target + query-required supporting boxes \\
\addlinespace
Image Captioning~(ImgCap.) & Coverage-constrained caption & \cellcolor{black!7}Not required: count and category statements as Core Facts \\
\bottomrule
\end{tabular}
\end{table*}

\begin{table*}[!t]
\centering
\footnotesize
\setlength{\tabcolsep}{4pt}
\renewcommand{\arraystretch}{1.15}
\caption{Principal task-specific validity and selection controls used to construct Validation and Test examples.}
\label{tab:principal-task-controls}
\begin{tabular}{@{}>{\raggedright\arraybackslash}p{\dimexpr0.23\textwidth-4pt\relax}
                  >{\raggedright\arraybackslash}p{\dimexpr0.77\textwidth-4pt\relax}@{}}
\toprule
Task & Principal Validity and Selection Controls \\
\midrule
\textbf{Object Detection} & Preserve variation in target count, object scale, and scene density, including small and crowded cases. \\
\addlinespace
\textbf{Object Presence} & Certified absence; Yes/No balance within each source--query-category condition; challenging co-occurrence negatives. \\
\addlinespace
\textbf{Multi-label Classification} & Suppress dominant label sets and strong category co-occurrences while retaining multi-category scenes and rare combinations. \\
\addlinespace
\textbf{Object Counting} & Cover count ranges 1, 2--3, 4--7, 8--15, and 16+, with each range containing at most 30\% of positive examples; certified zeros comprise about 10\% of evaluation. \\
\addlinespace
\textbf{Point-Prompted Recognition} & Require uniquely identifying points and same-image counterfactuals with at least two answer categories per retained image. \\
\addlinespace
\textbf{Spatial Relation} & Retain unambiguous 8-way relations; limit dense-scene pair contributions while preserving pair diversity. \\
\addlinespace
\textbf{Count Comparison} & Balance operand order; constrain pair-conditioned winner bias; retain equal cases while limiting trivial ties; control normalized count margins among non-equal cases. \\
\addlinespace
\textbf{Visual Grounding} & Require at least two same-category candidates and a unique target; limit target reuse; vary directional, ordinal, size, and anchor-relative cues. \\
\addlinespace
\textbf{Image Captioning} & Require multiple foreground categories or at least three objects from one category; retain scenes with meaningful spatial structure. \\
\bottomrule
\end{tabular}
\end{table*}

\paragraph{Dataset overview.}
\datasetname{} is a unified object-centric SAR vision--language benchmark built upon object annotations from four established SAR datasets: M4-SAR, SARDet-100K, RSAR, and HRSID~\citep{wang2025m4sar,li2024sardet,zhang2025rsar,wei2020hrsid}. The shared object pool contains 167,803 SAR images and 754,313 foreground objects from nine categories, from which 1,174,258 examples are constructed across nine task interfaces. Figure~\ref{fig:dataset-overview} summarizes the dataset composition and the scene and object variation retained in the evaluation splits.

\paragraph{Task interfaces.}
\datasetname{} supports nine tasks: eight structured tasks and Image Captioning. Table~\ref{tab:task-definition} lists these tasks together with their Task Answers and Visual Evidence requirements. Among the eight structured tasks, all except Object Detection define task-specific Visual Evidence to support the Task Answer. For Object Detection, the bounding-box Answer itself serves as Visual Evidence, so no separate Evidence output is required. Image Captioning uses free-form text and does not require Evidence; its category and count statements are evaluated as Core Facts.

\paragraph{Comparison with existing benchmarks.}
SARLANG-1M~\citep{sarlang2025} emphasizes broad semantic coverage, while SARChat-Bench-2M~\citep{sarchat2025} provides large-scale multi-task dialogue supervision. \datasetname{} takes a complementary direction toward verifiable and diagnostic object-centric evaluation, with four main differences.

\begin{enumerate}[label=\arabic*),leftmargin=1.4em,itemsep=6pt,topsep=4pt]
\item \textit{\datasetname{} defines task-specific Visual Evidence requirements.} Localized outputs appear in prior SAR benchmarks for selected tasks; \datasetname{} additionally specifies whether each query requires a valid witness, a complete object set, or role-specific objects, and evaluates Answer, Evidence, and Joint correctness accordingly.

\item \textit{\datasetname{} applies task-specific controls to improve the diagnostic value of tasks shared with existing benchmarks.} For example, count-one cases comprise 20.3\% of SARFACT Counting Test examples, compared with 64.0\% in the evaluated SARLANG subset. SARFACT also includes certified zero-count cases and substantially more high-count examples. Controls for the remaining tasks are summarized in Table~\ref{tab:principal-task-controls}.

\item \textit{\datasetname{} reconstructs split boundaries to prevent verified related content from leaking across splits.} Images linked by exact transformations, verified scene overlap, or explicit lineage are grouped and assigned to a single split. A corresponding audit of SARLANG found 5,106 related-content components crossing Train and Test under exact transformations and verified scene overlap, affecting 9,248 of 14,490 Test images; the audit criteria and complete results are reported in Appendix~\ref{app:sarlang-split-audit}.

\item \textit{Captioning combines free-form description with explicit foreground-fact coverage.} Whereas SARLANG provides broad free-form descriptions, \datasetname{} references are constructed to cover supported foreground categories, their counts, and scene-level organization. This design preserves descriptive flexibility while making factual coverage and correctness directly measurable: CIDEr-D evaluates reference similarity, while Core Fact metrics assess explicit category and count statements.
\end{enumerate}

\subsection{Dataset Construction}
\label{sec:dataset-construction}

\paragraph{Reliable Object Fact Construction.}
Source annotations are aligned into a common representation by mapping category names to a unified namespace and converting each image-clipped native object polygon to its tight horizontal bounding box. Source-specific annotation scope is retained to distinguish certified absence from unannotated categories. For visual content shared across sources, duplicate annotations are identified and checked for consistency; conflicting cases are discarded, while consistent annotations are deduplicated and retained as canonical object facts.

\paragraph{Benchmark Splits.}
Cross-split leakage is substantial in the source datasets.
Table~\ref{tab:cross-split-leakage} reports the pixel-identical leakage found under right-angle rotations and reflections. SARFACT reconstructs its splits from verified content relations rather than inheriting source-native assignments. Pixel-identical and verified near-identical images are consolidated to one representative, while non-identical images linked by partial scene overlap or shared lineage are assigned to the same split. Splits are defined at the image level, and all task records generated from an image inherit its assignment. This construction removes pixel-identical content across SARFACT splits. Under this constraint, a target Train/Validation/Test ratio of 75\%/10\%/15\% yields 126,452, 16,337, and 25,014 images, respectively.

\paragraph{Task-Specific Example Construction.}

Construction separates sample validity from evaluation-set composition. Candidate examples are first generated only when the query, Task Answer, and any required Visual Evidence are unambiguous under the corresponding task definition. Validation and Test examples are then selected to limit dominant answer, category, and composition patterns while retaining rare, difficult, and compositionally rich cases. Table~\ref{tab:principal-task-controls} summarizes the principal controls; additional selection bounds and validity constraints are reported in Appendix~\ref{app:detailed-task-controls}.
\paragraph{Natural-Language Query Realization.}
Each task uses 10 AI-generated query templates that are manually reviewed for clear intent, consistent task semantics, and no cross-task ambiguity.

\paragraph{Caption Realization.}
All captions are generated and refined by GPT-6 Astra under object-fact constraints. Initial captions are generated from neutral renderings of the annotated object geometry and structured facts. The human audit identifies spatial wording and object grouping as the main sources of disagreement with human visual judgments. GPT-6 Astra therefore reviews each caption against the original SAR image and native object regions, retaining it or revising its spatial descriptions and object grouping. The accepted Validation and Test captions serve as evaluation references.

\begin{figure*}[!t]
\centering
\includegraphics[width=\textwidth]{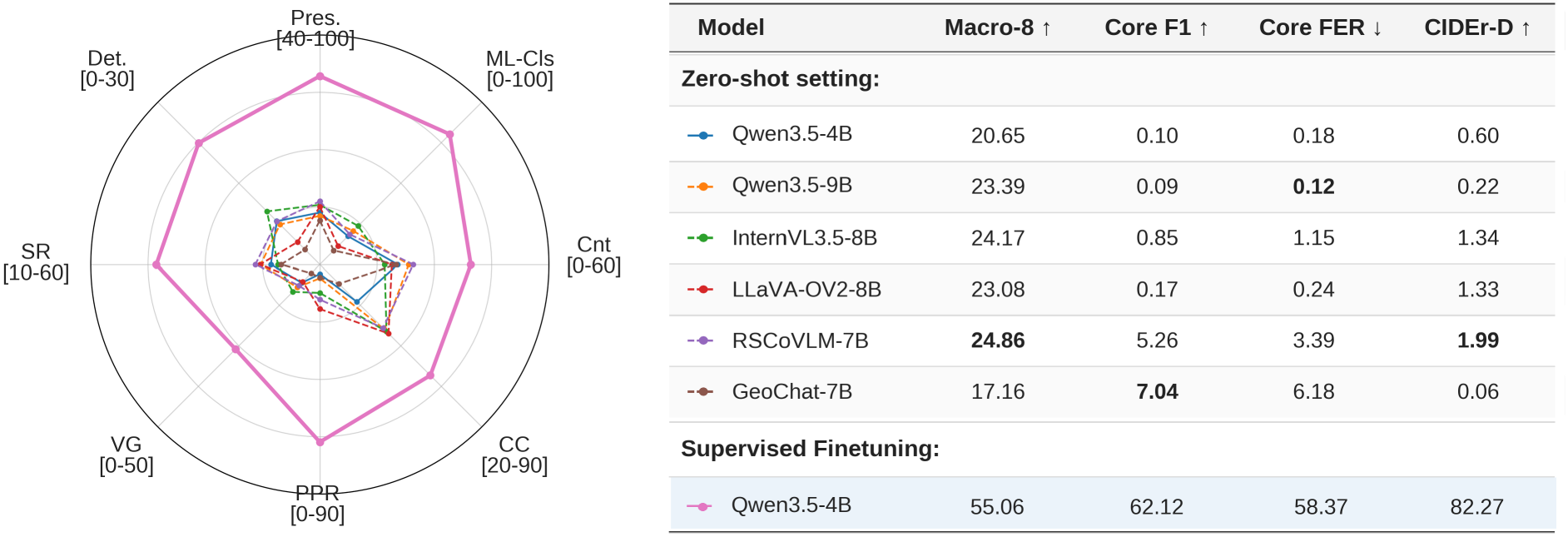}
\caption{\textbf{Answer-only performance on the \datasetname{} Test set.} Left: task-wise profiles over the eight structured tasks for the six zero-shot models and supervised Qwen3.5-4B, using the task-specific display ranges shown on the axes. Right: Macro-8 and Image Captioning results; CIDEr-D is scaled by 100, while the other scores are percentages.}
\label{fig:task-performance}
\end{figure*}

\subsection{Quality Assurance}
\label{sec:quality-assurance}

Quality assurance combines full-corpus verification of structured records with targeted human caption assessment. Programmatic checks cover task semantics, Answer--Evidence consistency, cross-task fact consistency, and annotation conflicts. A non-probability audit before spatial-language refinement retains 500 judgments from 10 reviewers over 429 captions. Its judgment-level pass rate is 89.60\% (448/500), and pass/non-pass agreement is 87.32\% (62/71) for captions with two reviews. These descriptive results are not corpus-wide estimates. Detailed protocols are provided in Appendix~\ref{app:quality-assurance}.

\subsection{Evaluation Protocol}
\label{sec:recommended-evaluation}

\paragraph{Answer evaluation.}

Task Answers and Visual Evidence are evaluated separately. Answer evaluation follows each task's native output: exact accuracy for five structured tasks, example-level Jaccard for Multi-label Classification~\citep{Godbole_2004,Tsoumakas_2007}, GRIT Localization Accuracy for Object Detection~\citep{gupta2022gritgeneralrobustimage}, and Acc@IoU$\geq0.25$ for Visual Grounding~\citep{Sun_2023_CVPR}. Image Captioning uses CIDEr-D~\citep{Vedantam_2015_CVPR}, Core Fact F1, and Core Factual Error Rate (Core FER); the Core metrics measure supported category and count facts and their explicit contradictions. Macro-8 averages the Answer scores of the eight structured tasks.

\paragraph{Evidence and Joint evaluation.}

For the seven tasks with a separate Evidence requirement, Evidence F1, Evidence Exact, and Joint Accuracy are computed on examples with nonempty ground-truth Evidence, using one-to-one box matching at IoU$\geq0.25$. Evidence F1 measures partial support, Evidence Exact requires the complete task-specific Evidence with no additional boxes, and Joint Accuracy requires the Task Answer and Evidence to be correct on the same example. Formal definitions of all Answer, caption, Evidence, and Joint metrics are provided in Appendix~\ref{app:evaluation-metrics}.

\begin{table}[!t]
\centering
\footnotesize
\renewcommand{\arraystretch}{1.08}
\caption{\textbf{Pixel-identical cross-split leakage.} Images are matched under right-angle rotations and reflections. Counts are followed by their percentages of all images in each row; source rows are not additive because datasets share images.}
\label{tab:cross-split-leakage}
\begin{tabular*}{\columnwidth}{@{\extracolsep{\fill}}lrrr@{}}
\toprule
Dataset & Images & Identical & Cross-split \\
\midrule
M4-SAR & 112,174 & 25,954 (23.1\%) & 16,613 (14.8\%) \\
SARDet-100K & 116,598 & 18,483 (15.9\%) & 2,745 (2.4\%) \\
RSAR & 95,842 & 5,918 (6.2\%) & 2,024 (2.1\%) \\
HRSID & 5,604 & 6 (0.1\%) & 4 (0.1\%) \\
All sources (unique) & 220,803 & 29,982 (13.6\%) & 17,308 (7.8\%) \\
\midrule
\textbf{SARFACT} & \textbf{167,803} & \textbf{0 (0.0\%)} & \textbf{0 (0.0\%)} \\
\bottomrule
\end{tabular*}
\end{table}

\begin{figure*}[!t]
\centering
\scalebox{1}[1.010]{\includegraphics[width=0.98\textwidth]{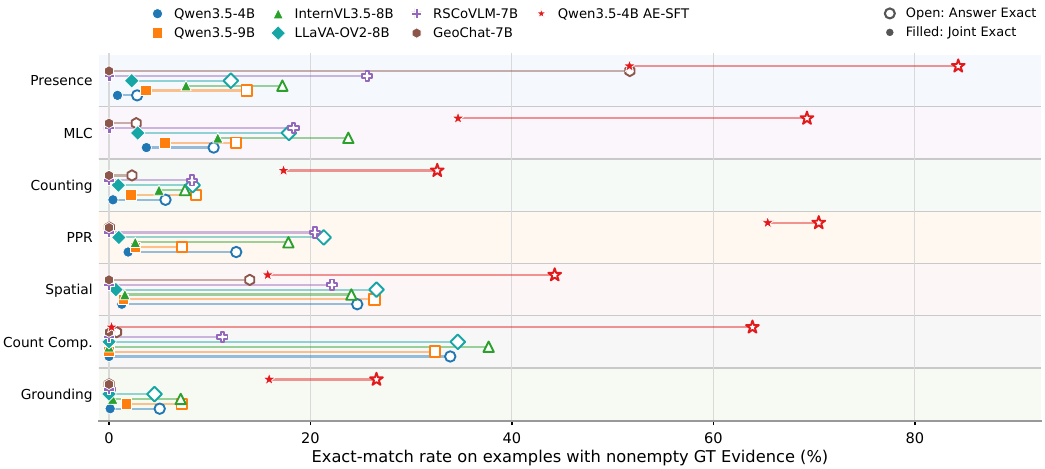}}
\caption{\textbf{Answer and Joint Exact under Answer--Evidence generation.} The figure compares Answer Exact with Joint Exact. Results are computed on Test examples with nonempty ground-truth Evidence. Joint Exact requires both the Answer and complete Visual Evidence to be correct; a larger gap reveals a stronger mismatch between Answer correctness and Evidence completeness.}
\label{fig:zero-shot-ae-fixed}
\end{figure*}

\section{Experiments}
\label{sec:results}

Experiments cover three settings. 1)~Zero-shot evaluation tests whether existing VLMs can produce correct Answers and the required Visual Evidence without \datasetname{} training. 2)~Supervised experiments compare learning Answers alone with directly learning Answers and Evidence together. 3)~Detector-assisted experiments first measure whether the required Evidence is recoverable from detector proposals, then compare fixed rules with learned query-conditioned selection. Limitations on the dataset's scope and the interpretation of these results are discussed in Sec.~\ref{sec:limitations}.

\subsection{Zero-shot Answers and Visual Evidence}
\label{sec:zero-shot-benchmark}

Zero-shot evaluation covers Qwen3.5-4B and Qwen3.5-9B~\citep{qwen3.5}, InternVL3.5-8B~\citep{wang2025internvl3_5}, LLaVA-OneVision-2-8B-Instruct~\citep{an2026llavaonevision2nextgenerationperceptualintelligence}, RSCoVLM-7B-2512~\citep{li2026rscovlm}, and GeoChat-7B~\citep{kuckreja2023geochat}. The first four are general-purpose VLMs, while RSCoVLM and GeoChat are specialized for remote sensing. All models are evaluated without \datasetname{} training on the rebuilt Test split using the released evaluator.

The zero-shot entries in Figs.~\ref{fig:task-performance} and~\ref{fig:zero-shot-ae-fixed} report Answer-only and Answer--Evidence results, respectively. To reduce format-related scoring errors, the evaluator recognizes semantically equivalent Answers and parses recoverable formatting deviations. The results reveal four main patterns in current VLM performance.

\noindent\textit{1) Zero-shot Answer performance remains limited and varies across tasks.} Macro-8 ranges from 17.16\% to 24.86\%, and no model performs consistently best. Larger model scale and remote-sensing specialization bring gains on individual tasks but no uniform improvement. Point-Prompted Recognition, Visual Grounding, and Object Detection all remain below 18\%.

\noindent\textit{2) Correct Answers often lack complete Evidence.} The results show a clear gap between Answer and Joint performance. Count Comparison provides the clearest example: general-purpose VLMs achieve 32.4--37.7\% accuracy, but none supplies both object sets required to verify the comparison. Answer accuracy alone therefore does not show whether the required object support is present.

\noindent\textit{3) Evidence performance depends on what each task requires the boxes to show.} Requiring multiple boxes is not a single localization problem: the boxes may form a complete object set, encode query-specific context and roles, or cover two compared sets. Among exact Counting answers, complete Evidence ranges from 7.0\% to 65.8\% across the four general-purpose VLMs, whereas Count Comparison remains at 0\% for all six models. The model must therefore select the objects specified by the query and return the complete required support.

\noindent\textit{4) Free-form captions rarely contain the expected object facts.} The four general-purpose VLMs mainly describe brightness, texture, scattering patterns, or general scene structure, while 97.7--99.7\% of their captions contain no scored category or count claim. Their low Core FER therefore reflects the absence of scored factual content rather than reliable factual descriptions.

\begin{table*}[!t]
\centering
\footnotesize
\setlength{\tabcolsep}{2.7pt}
\renewcommand{\arraystretch}{1.10}
\caption{\textbf{Detector-assisted Evidence selection (\%).} Oracle E-Exact measures complete-Evidence recoverability from frozen detector proposals. A is the task-native Answer score. All metrics are computed on the same Test examples with nonempty ground-truth Evidence.}
\label{tab:detector-assisted-comparison}
\begin{tabular*}{0.96\textwidth}{@{\extracolsep{\fill}}lr||rrr|rrr@{}}
\toprule
& Detector Oracle & \multicolumn{3}{c}{AO-SFT+Rules} & \multicolumn{3}{c}{Learned Selector} \\
\cmidrule(lr){2-2}\cmidrule(lr){3-5}\cmidrule(lr){6-8}
Task & E-Exact & A & E-Exact & J & A & E-Exact & J \\
\midrule
Object Presence & 88.38 & 85.85 & 69.11 & 65.51 & 89.19 & 60.83 & 60.83 \\
Multi-label Classification & 82.36 & 80.23 & 52.27 & 45.62 & 84.12 & 41.58 & 41.49 \\
Object Counting & 54.81 & 37.37 & 25.28 & 18.66 & 36.03 & 20.51 & 20.51 \\
Point-Prompted Recognition & 60.73 & 69.60 & 40.20 & 33.05 & 81.26 & 47.39 & 47.21 \\
Spatial Relation & 63.61 & 45.69 & 26.23 & 18.49 & 46.97 & 22.71 & 20.21 \\
Count Comparison & 19.00 & 67.75 & 1.81 & 1.50 & 67.00 & 0.44 & 0.44 \\
Visual Grounding & 63.75 & 26.02 & 28.50 & 14.92 & 28.32 & 20.60 & 18.38 \\
\midrule
Macro-7 & 61.81 & 58.93 & 34.77 & 28.25 & 61.84 & 30.58 & 29.87 \\
\bottomrule
\end{tabular*}
\end{table*}

\subsection{Learning Task Answers and Direct Evidence}
\label{sec:direct-evidence-learning}

Supervised experiments examine learning both task-specific Answers and task-dependent Visual Evidence. Qwen3.5-4B uses one shared nine-task LoRA adapter in each of two settings: Answer-only (AO) training supervises the task-specific Answer, whereas direct Answer--Evidence (AE) training additionally supervises the required Evidence for the seven applicable tasks. Both settings share training examples, Answer targets, sampling, and optimization; their reported checkpoints are fixed before Test evaluation. Training details are provided in Appendix~\ref{app:direct-generation-training}.

Figures~\ref{fig:task-performance} and~\ref{fig:zero-shot-ae-fixed} show how supervision affects Task Answers and their supporting Evidence. The results reveal four main findings.

\noindent\textit{1) Answer supervision improves semantic Answers much more than generated coordinates.} AO training raises Macro-8 by 34.41 points, from 20.65\% to 55.06\%. Multi-label Classification and Point-Prompted Recognition, whose Answers are category labels, gain more than 62 points; Visual Grounding and Object Detection gain only 14.5--20.4 points and remain below 27\%. Under the same next-token objective, the model therefore learns semantic Answers more effectively than precise box coordinates.

\noindent\textit{2) Direct Evidence supervision largely preserves Task Answer performance.} Across the seven tasks with separate Evidence, the mean Answer score changes by only $-0.79$ points, from 59.72\% under AO training to 58.93\% under direct AE training. The low Joint scores therefore cannot be explained by a collapse in Answer performance after Evidence is added; the main unresolved difficulty is producing the required Evidence.

\noindent\textit{3) Direct Evidence learning depends on what the Evidence contract requires.} Point-Prompted Recognition reaches 65.39\% Joint Exact when the point prompt anchors one relevant object. Count Comparison retains 63.88\% Answer Exact but reaches only 0.25\% Joint Exact because both compared object sets must be complete. The contrast shows that generating one anchored box and reconstructing multiple query-defined object sets present fundamentally different Evidence-learning demands.

\noindent\textit{4) Caption supervision elicits object facts but does not make them reliable.} Captions without a scored category or count claim fall from 99.64\% to 5.00\%, and Core Fact F1 rises from 0.10\% to 62.12\%. Core FER nevertheless remains 58.37\%, with the certified contradictions arising from incorrect quantities. Supervision changes what the model describes, but many of the quantities it states remain wrong.

\subsection{Detector-assisted Evidence Selection}
\label{sec:detector-assisted-evidence}

An auxiliary object detector provides a direct route to localized candidates for Visual Evidence. Converting them into Evidence presents two challenges: rejecting false-positive boxes and selecting the query-related boxes that constitute the required Visual Evidence.

Table~\ref{tab:detector-assisted-comparison} compares three uses of proposals from the same detector trained on the \datasetname{} Train split. \textit{Detector Oracle} uses ground-truth matching to measure proposal coverage; \textit{AO-SFT+Rules} attaches fixed-rule selections to AO-SFT Answers; and \textit{Learned Selector} jointly predicts Answers and selects proposals. Implementation details are provided in Appendix~\ref{app:detector-assisted-implementation}.

\noindent\textit{1) Proposal coverage places a task-dependent ceiling on complete Evidence recovery.} Oracle matching selects the best available proposal for each required object and discards unmatched proposals. Even with this matching, Macro-7 E-Exact reaches only 61.81\%, leaving a 38.19-point coverage gap. Count Comparison is the most difficult task at 19.00\% because both compared object sets must be recovered completely.

\noindent\textit{2) Fixed rules handle simple witness selection but remain limited by proposal filtering and query-specific object roles.} AO-SFT+Rules reaches 69.11\% E-Exact for Object Presence, where any matching detection can serve as a witness. For Spatial Relation, it reaches only 26.23\% despite 63.61\% oracle coverage; the gap reflects both proposal filtering and the inability of category labels to identify the subject--reference pair. Better detection alone therefore cannot guarantee correct Visual Evidence.

\noindent\textit{3) Learned selection produces a task-specific rather than general improvement.} The Learned Selector improves Macro-7 Joint correctness by only 1.62 points, with its clearest gain of 14.16 points occurring in Point-Prompted Recognition. Here, the point cue directly anchors the relevant proposal. The smaller or negative changes on the remaining tasks indicate that the selector does not yet consistently resolve their set-completion and role-assignment requirements.

\subsection{Limitations}
\label{sec:limitations}

SARFACT repurposes public SAR detection datasets and therefore inherits their annotation scope and boundaries. Its nine-category vocabulary covers only a subset of SAR applications; source-scoped annotations do not guarantee physical completeness, horizontal boxes discard object orientation, and a single reference caption cannot represent all valid scene descriptions. Box-based Evidence does not capture diffuse backscatter or global scene context. Public source images may also have appeared in foundation-model pretraining, which benchmark splitting cannot rule out.

\section{Conclusion}
\label{sec:discussion}

This work introduces \datasetname{}, a 1.17M-example benchmark spanning nine SAR vision--language tasks and evaluating task-native Answers together with query-dependent Visual Evidence where required. Experiments show that Answer correctness and object support remain distinct challenges: correct Answers often lack complete Evidence, and successful Evidence generation requires both object localization and query-conditioned selection. \datasetname{} provides a foundation for developing SAR vision--language models whose outputs are both task-correct and supported by identifiable image content.

\appendix
\section*{Appendix}
The appendix provides task-specific Evidence definitions, dataset-construction and quality-assurance details, evaluation metrics, and complete experimental settings and results.
\label{report:appendix-start}
\renewcommand{\thesection}{\Alph{section}}
\captionsetup{font=small}

\setcounter{table}{0}
\setcounter{figure}{0}
\renewcommand{\thetable}{S\arabic{table}}
\renewcommand{\thefigure}{S\arabic{figure}}
\makeatletter
\renewcommand{\theHtable}{S.\arabic{table}}
\renewcommand{\theHfigure}{S.\arabic{figure}}
\makeatother
\section{Task-specific Evidence Contracts}
\label{app:detailed-task-formulations}

This section specifies the task-specific Evidence contracts summarized in Sec.~\ref{sec:dataset-overall}. The Visual Evidence needed to support an Answer depends on the information requested by the query. It may require one admissible witness, a complete object set, or objects with specified roles or ranks. Table~\ref{tab:task-definition} summarizes these requirements, and the exact contracts are given below. Each ground-truth Evidence set is derived from the query and canonical object annotations independently of the model prediction. Object Detection and Image Captioning have no separate box Evidence target: the Detection Answer is already the complete queried-category box set, while Captioning is evaluated through category and count Core Facts. The seven task-specific contracts are:

\begin{itemize}
  \item \textit{Object Presence}: any one annotated instance of the queried category for a positive example; Evidence is empty for certified absence.
  \item \textit{Multi-label Classification}: one localized witness for each ground-truth positive category; any annotated instance of that category is admissible.
  \item \textit{Object Counting}: the complete set of annotated instances of the queried category; Evidence is empty when the certified count is zero.
  \item \textit{Point-Prompted Recognition}: the complete bounding box of the unique annotated object containing the query point.
  \item \textit{Spatial Relation}: the ordered subject and reference boxes, with their semantic roles retained.
  \item \textit{Count Comparison}: the complete annotated instance sets for both queried categories, with the first/second query roles retained.
  \item \textit{Visual Grounding}: the target box and the boxes needed to verify the referring cue:
  \begin{enumerate}[label=\arabic*),leftmargin=1.4em,itemsep=2pt,topsep=3pt]
    \item for a directional ordinal (e.g., ``the second ship from the left''), Evidence contains the target box and the boxes of all same-category objects that precede it in the stated ordering;
    \item for an anchor-relative expression (e.g., ``the ship nearest the harbor''), Evidence contains the target and referenced-anchor boxes;
    \item for a directional extreme (e.g., ``the leftmost ship''), Evidence contains the target and second-most-extreme same-category boxes; and
    \item for a size extreme (e.g., ``the largest ship''), Evidence contains the target and next-ranked same-category boxes by size.
  \end{enumerate}
\end{itemize}

\section{Dataset Construction}
\label{app:detailed-construction}

The additional construction details follow the dataset pipeline: object-fact validation, leakage-aware split assignment, and task-specific sample selection.

\begin{table*}[htbp]
\centering
\footnotesize
\setlength{\tabcolsep}{3.5pt}
\caption{Task-example counts by split.}
\label{tab:task-counts}

\begin{tabular*}{\textwidth}{@{\extracolsep{\fill}}lrrrrrrrrrr@{}}
\toprule
Split & Det. & Pres. & ML-Cls. & Cnt. & PPR & SR & CC & VG & ImgCap. & Total \\
\midrule
Train & 139,496 & 91,408 & 117,296 & 154,995 & 46,200 & 243,432 & 24,440 & 238,654 & 26,902 & 1,082,823 \\
Validation & 8,000 & 3,830 & 5,534 & 6,111 & 1,640 & 4,500 & 1,000 & 4,000 & 1,969 & 36,584 \\
Test & 12,000 & 5,938 & 7,547 & 8,779 & 2,684 & 7,000 & 1,600 & 6,000 & 3,303 & 54,851 \\
\midrule
Total & 159,496 & 101,176 & 130,377 & 169,885 & 50,524 & 254,932 & 27,040 & 248,654 & 32,174 & 1,174,258 \\
Share (\%) & 13.58 & 8.62 & 11.10 & 14.47 & 4.30 & 21.71 & 2.30 & 21.18 & 2.74 & 100.00 \\
\bottomrule
\end{tabular*}
\end{table*}

\begin{table*}[!t]
\begin{minipage}[t]{0.485\textwidth}
\centering
\footnotesize
\setlength{\tabcolsep}{3.8pt}
\renewcommand{\arraystretch}{1.08}
\captionof{table}{Retained images from each source and those belonging to components that cross source-provided split boundaries. Percentages use retained images as denominators. Rows are not additive; sources share images.}
\label{tab:related-content-audit}
\begin{tabular*}{\linewidth}{@{\extracolsep{\fill}}lrr@{}}
\toprule
Source dataset & Retained images & Related across splits \\
\midrule
M4-SAR & 80,289 & 62,988 (78.5\%) \\
SARDet-100K & 87,514 & 49,787 (56.9\%) \\
RSAR & 75,698 & 44,043 (58.2\%) \\
HRSID & 4,884 & 4,725 (96.7\%) \\
\bottomrule
\end{tabular*}
\end{minipage}
\hfill
\begin{minipage}[t]{0.485\textwidth}
\centering
\footnotesize
\setlength{\tabcolsep}{3.5pt}
\renewcommand{\arraystretch}{1.12}
\captionof{table}{Related content crossing the released SARLANG Train/Test split. Rows are cumulative. Adding a relation can join previously separate components, so the component count may decrease while image coverage increases.}
\label{tab:sarlang-split-audit}
\begin{tabular*}{\linewidth}{@{\extracolsep{\fill}}lrrr@{}}
\toprule
Relations included & \shortstack[r]{Cross-split\\components} & \shortstack[r]{Train\\images} & \shortstack[r]{Test\\images} \\
\midrule
Exact matches & 649 & 679 & 676 \\
$+$ Verified geometry & 5,106 & 44,155 & 9,248 \\
$+$ Released lineage & 5,087 & 49,928 & 10,801 \\
\bottomrule
\end{tabular*}
\end{minipage}
\end{table*}

\begin{table*}[!t]
\centering
\footnotesize
\setlength{\tabcolsep}{4.5pt}
\renewcommand{\arraystretch}{1.12}
\caption{Task-specific candidate-validity criteria and held-out composition controls. A dash indicates that the validated object facts in Sec.~\ref{app:canonical-object-facts} require no additional task-specific validity filter.}
\label{tab:detailed-construction-controls}
\begin{tabular}{@{}>{\raggedright\arraybackslash}p{0.17\textwidth}
>{\raggedright\arraybackslash}p{0.32\textwidth}
>{\raggedright\arraybackslash}p{\dimexpr0.51\textwidth-18pt\relax}@{}}
\toprule
Task & Additional validity criterion & Held-out composition control \\
\midrule
\textbf{Object Detection} & -- & Category: each queried category $\leq24\%$; lower-frequency categories are preserved. Coverage: object scale, queried-object count, and scene density. \\
\addlinespace
\textbf{Object Presence} & Positive: $\geq1$ retained instance. Negative: certified absence. & Balance: Yes/No within each valid source $\times$ query-category group. Difficulty: contextually challenging negatives are preferentially retained; no fixed global target. \\
\addlinespace
\textbf{Multi-label Classification} & -- & Caps: positive-label incidence $\leq30\%$; exact label-set frequency $\leq15\%$; pair-set frequency conditional on either member $\leq65\%$. Coverage: multi-label scenes 20--40\%; retain scenes with $\geq3$ categories and rare label combinations. \\
\addlinespace
\textbf{Object Counting} & Zero: certified absence. Positive: complete retained instance set for the queried category. & Positive-count ranges: 1, 2--3, 4--7, 8--15, and 16+ at 20--30\%, 20--30\%, 18--30\%, 10--20\%, and 3--10\%, respectively. Certified zero-count share: $\approx10\%$. \\
\addlinespace
\textbf{Point-Prompted Recognition} & Point: exactly one annotated object contains the query point. & Categories with sufficient same-image counterfactuals: airport, bridge, harbor, oil tank, playground, and ship. Group: 2--4 valid answer categories. Answer-category cap: $\leq30\%$. \\
\addlinespace
\textbf{Spatial Relation} & Object-level: minimum box side $\geq4$ px after long side $\rightarrow1{,}024$ px. Object-pair: centroid separation between the two objects $\geq2\%$ of image diagonal; pairwise-direction margin $\geq5^\circ$ from a directional boundary; overlap $<50\%$ of smaller-box area. & Pair cap: any unordered endpoint-category pair $\leq20\%$. Endpoint cap: any category $\leq30\%$. Cross-category share: $\geq28\%$. \\
\addlinespace
\textbf{Count Comparison} & Source scope: both queried categories are evaluable. Counts: complete retained instance sets for both categories. & Equal cases: 15--25\%; 1-vs-1 $\leq40\%$ of the equal subset. Pair cap: bridge--playground $\leq35\%$. Winner balance: either category $\leq65\%$ of non-equal cases. Scene diversity: $\geq3$ categories in 20--45\%. Margin coverage: varied $\lvert a-b\rvert/(a+b)$ for queried counts $a,b$. \\
\addlinespace
\textbf{Visual Grounding} & Candidate set: $\geq2$ same-category objects. Target: exactly one object satisfies the query. Directional/ordinal: edge-order gap $\geq2\%$ of the corresponding image span. Size: area ratio $\geq2$. Nearest/farthest: the same target under centroid and minimum box-boundary distance, with a first-to-second gap $\geq2\%$ of image diagonal. & Reuse: $\leq2$ examples per content and $\leq1$ per image--target pair. Caps: target-category incidence $\leq20\%$ and any individual modifier $\leq12\%$. \\
\addlinespace
\textbf{Image Captioning} & -- & Eligibility: multiple foreground categories or $\geq3$ objects from one category. Caps: positive-category incidence $\leq30\%$ and exact category composition $\leq15\%$. Coverage: scenes with $\geq3$ categories, rare categories, and high object counts. \\
\bottomrule
\end{tabular}

\setlength{\tabcolsep}{4pt}
\renewcommand{\arraystretch}{1.45}
\caption{Query-template variables and representative templates.}
\label{tab:template-interfaces}
\begin{tabular}{@{}>{\raggedright\arraybackslash}p{0.12\textwidth}>{\raggedright\arraybackslash}p{0.30\textwidth}>{\raggedright\arraybackslash}p{\dimexpr0.58\textwidth-16pt\relax}@{}}
\toprule
Task & Template variables & Representative query template \\
\midrule
Det. & \texttt{\{category\}}, \texttt{\{category\_plural\}} & Detect and localize all \texttt{\{category\_plural\}} in this SAR image. \\
Pres. & \texttt{\{category\}}, \texttt{\{category\_plural\}} & Does this SAR image contain any \texttt{\{category\_plural\}}? \\
ML-Cls. & --- & List all object categories present in this SAR image. \\
Cnt. & \texttt{\{category\}}, \texttt{\{category\_plural\}} & How many \texttt{\{category\_plural\}} are present in this SAR image? \\
PPR & \texttt{\{x\}}, \texttt{\{y\}} & What object category is located at point [\texttt{\{x\}}, \texttt{\{y\}}]? \\
SR & \texttt{\{subject\}}, \texttt{\{reference\}} & In which direction is the \texttt{\{subject\}} relative to the \texttt{\{reference\}}? \\
CC & \texttt{\{a\_plural\}}, \texttt{\{b\_plural\}} & Compare the numbers of \texttt{\{a\_plural\}} and \texttt{\{b\_plural\}} in this SAR image. \\
VG & \texttt{\{referent\}} & Locate the \texttt{\{referent\}} in this SAR image. \\
ImgCap. & --- & Describe this SAR image in natural language. \\
\bottomrule
\end{tabular}
\end{table*}

\subsection{Reliable Object Fact Construction}
\label{app:canonical-object-facts}

This section details the object-fact validation procedures summarized in Sec.~\ref{sec:dataset-construction}. Object facts enter the final pool only if they satisfy three rules:

\begin{enumerate}[label=\arabic*),leftmargin=1.4em,itemsep=5pt,topsep=4pt]
  \item \textit{Only geometrically valid objects are retained.} Each native polygon is clipped to the image and converted to its tight horizontal bounding box. Its original geometry and provenance are retained. An object is excluded if less than 70\% of its annotated area remains after clipping.

  \item \textit{Object annotations must be consistent.} Exact duplicate boxes of the same category are removed within each image. When identical content appears in multiple sources, its annotations must agree on category presence, per-category counts, and box correspondence. Corresponding boxes must reach IoU $\geq 0.50$; otherwise, the content is excluded. Images are also excluded if boxes of different categories overlap at IoU $\geq 0.80$.

  \item \textit{Negative examples require certified absence.} A category is certified absent only when the source covers that category and reports a raw object count of zero. Removing an annotated positive object during filtering never creates a negative example.
\end{enumerate}

\subsection{Benchmark Splits}
\label{app:benchmark-splits}
\label{app:sarlang-split-audit}

This section provides the audit criteria and complete split-integrity results for Sec.~\ref{sec:dataset-construction}. Table~\ref{tab:task-counts} reports the resulting task-example counts by split.

\paragraph{Audit criteria.}
The audit records exact identity, verified geometric overlap, and released lineage. Exact identity requires pixel equality in the original orientation or after a right-angle rotation or reflection. Geometric overlap links non-identical images that share a full or partial scene. Lineage links images with a common parent-image, crop, acquisition, or tile identifier in the released data and does not imply pixel overlap.

Non-identical overlaps are recovered by candidate retrieval followed by native-resolution verification. Retrieval limits the search space; only verification establishes a relation. Each image is resized to at most 384 pixels on the longer side, and up to 160 Scale-Invariant Feature Transform (SIFT) descriptors are extracted~\citep{lowe2004sift}. Six 16-bit locality-sensitive hash tables over 64 retained descriptors return at most eight candidates per image~\citep{indyk1998ann}. Verification requires bidirectional support, at least 4,096 valid pixels, and coverage of at least 3\% of each image. It also requires image normalized cross-correlation (NCC) $\geq0.90$, gradient NCC $\geq0.80$, at least 16 spatially distributed textured blocks, and a margin of at least 0.03 between the highest and second-highest correlation peaks. Candidate retrieval is bounded and may miss additional geometric overlaps; the reported geometry-based counts are therefore conservative estimates.

All verified relations are joined into related-content components. A component containing images from different source-provided splits indicates potential leakage. Redundant copies are consolidated, while distinct related views are retained but assigned to the same SARFACT split. The same criteria are applied to the SARFACT source datasets and SARLANG.

\noindent\textbf{Audit results.}\ \textit{SARFACT.} Cross-split relations occur in every source dataset. Overall, 67.2\% of the retained images belong to components that cross source-provided split boundaries (Table~\ref{tab:related-content-audit}). After removing redundant images, SARFACT assigns every remaining component to a single split, so no verified component crosses the final SARFACT split boundaries.

\textit{SARLANG.} The released SARLANG splits also contain cross-split relations~\citep{sarlang2025}. Exact matching connects 676 Test images to components containing Train images. Adding verified scene overlap raises this count to 9,248 (63.8\%), and adding released lineage raises it to 10,801 (74.5\%) (Table~\ref{tab:sarlang-split-audit}). The added lineage relations merge some previously separate components, reducing the final component count.

\subsection{Task-specific Validity and Selection Controls}
\label{app:detailed-task-controls}

This section details the task-specific construction controls summarized in Sec.~\ref{sec:dataset-construction}. Task-specific construction follows two principles: 1) candidate validity retains only queries with an unambiguous Answer and, where applicable, an unambiguous Evidence requirement; and 2) held-out selection limits dominant categories, answers, and compositions while preserving task-relevant variation and rare or challenging cases. Table~\ref{tab:detailed-construction-controls} reports the corresponding criteria and bounds for each task. Selection controls are applied independently to Validation and Test; rounding and quality filtering may produce small deviations from the stated percentages.

\section{Query and Caption Realization}
\label{app:query-caption-realization}

\phantomsection\label{app:query-templates}
\noindent\textbf{Query templates.}\ Table~\ref{tab:template-interfaces} provides the variables and one representative query for each task discussed in Sec.~\ref{sec:dataset-construction}.

\begin{figure*}[!t]
\centering
\includegraphics[width=\textwidth,height=0.94\textheight,keepaspectratio]{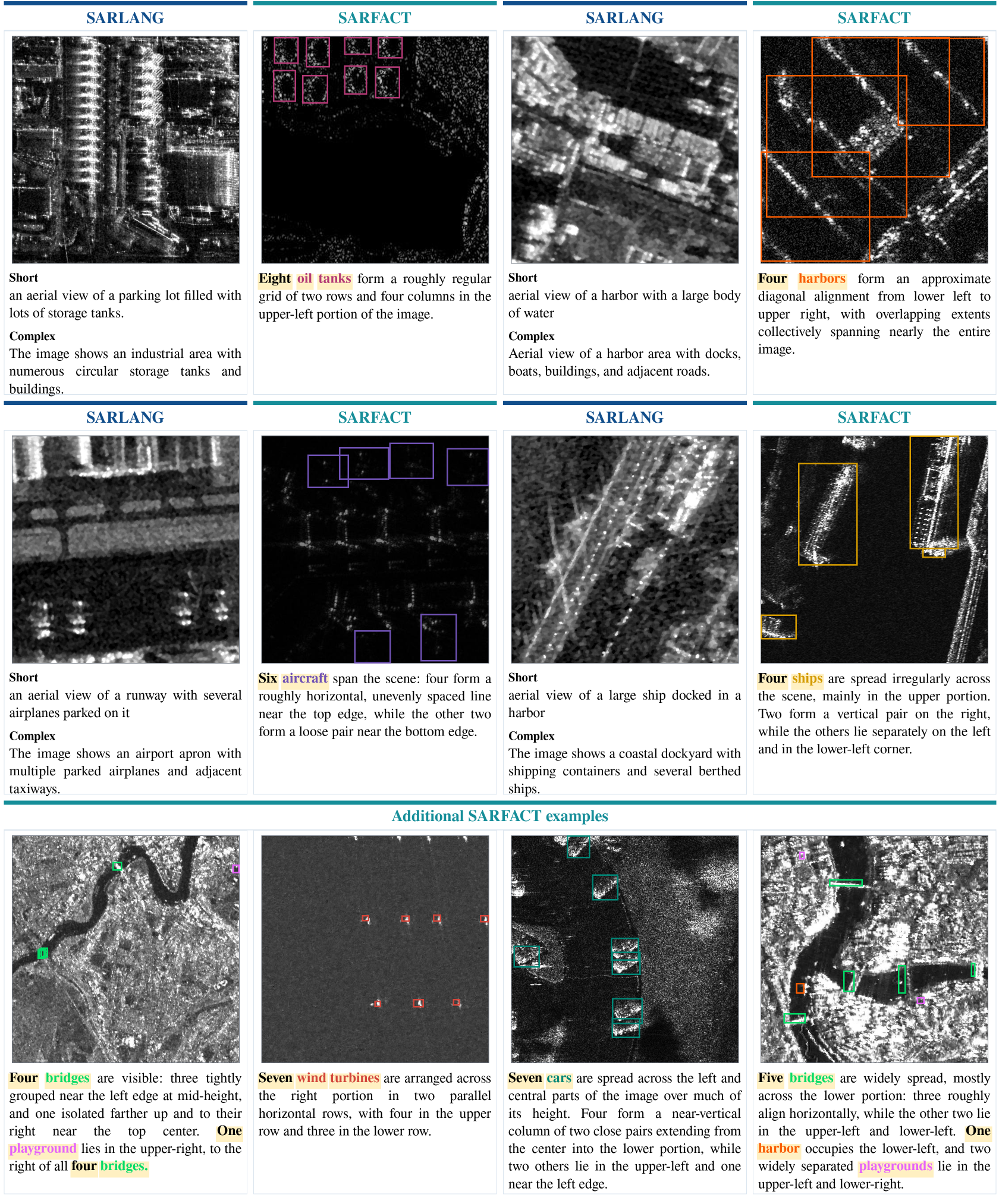}
\captionsetup{font=footnotesize}
\caption{\textbf{Caption examples from SARLANG and SARFACT.} Rows 1--2 place topic-matched SARLANG Short and Complex references beside SARFACT Test references from different images; row 3 adds four SARFACT examples. Colored boxes and highlighted count--category phrases connect each SARFACT caption to annotated object facts. The pairs compare annotation scope, not matched-image caption quality.}
\label{fig:caption-annotation-examples}
\end{figure*}

\phantomsection\label{app:caption-examples}
\noindent\textbf{Caption realization.}\ Figure~\ref{fig:caption-annotation-examples} extends the discussion in Sec.~\ref{sec:dataset-construction} with four topic-matched comparisons. Across these pairs, SARLANG emphasizes broad scene descriptions, whereas SARFACT preserves free-form description while explicitly covering annotated categories, counts, and scene organization. For oil tanks, SARLANG uses ``lots of'' or ``numerous''; SARFACT states eight tanks in two rows of four. The aircraft and ship pairs show the same contrast: SARFACT specifies six aircraft in two groups and four ships with their spatial arrangement, counts and layouts absent from the paired SARLANG captions. This explicit link to annotated objects makes factual coverage and correctness directly measurable.

\section{Quality Assurance}
\label{app:quality-assurance}

This section details the programmatic-verification and human-audit protocols summarized in Sec.~\ref{sec:quality-assurance}.

\subsection{Programmatic Verification}
\label{app:programmatic-verification}

Programmatic verification ensures that every released record remains consistent with the canonical object facts. It covers three aspects:

\noindent\emph{1) Structured-record validity.} Task membership, Task Answer, and required Evidence are recomputed from the referenced objects and compared with the released fields. Records with unresolved references, invalid geometry, split inconsistency, or semantic mismatch are rejected.

\noindent\emph{2) Cross-task consistency.} Records derived from the same image must agree whenever they reuse categories, counts, object identities, or boxes.

\noindent\emph{3) Caption factuality.} Each caption must cover the required foreground facts without adding unsupported claims. Deterministic checks compare category coverage, quantities, object and group references, and spatial statements with the annotated geometry. Candidates that fail these checks are regenerated or reviewed before retention.

\subsection{Human Caption Audit Protocol}
\label{app:human-caption-audit}

The human audit examines caption quality against the SAR image and reference boxes. Its sample selection and review protocol are detailed below.

\noindent\emph{1) Sample selection.} Audit samples are selected to cover both the common structure of the dataset and cases likely to expose caption errors. The audit contains 400 representative assignments stratified by split, source, category count, and object density, together with 100 challenge assignments emphasizing underrepresented categories, compositions, scales, layouts, and dense scenes. Selection is independent of model confidence or apparent fluency.

\noindent\emph{2) Review protocol.} Each assignment asks a reviewer to assess the caption against the SAR image and reference boxes for factual consistency, foreground coverage, spatial fidelity, linguistic quality, and overall acceptability. Suspected source-annotation problems may be flagged, but reviewers do not re-annotate the image. Ten reviewers provide 500 judgments over 429 captions, including 71 captions assigned to two reviewers.

\begin{table*}[!t]
\centering
\footnotesize
\setlength{\tabcolsep}{0.5pt}
\renewcommand{\arraystretch}{1.12}
\caption{Answer-only zero-shot performance on the eight structured tasks of the SARFACT Test set (\%). Macro-8 is the unweighted mean across the eight tasks.}
\label{tab:zero-shot-structured-full}
\begin{tabular}{@{}>{\raggedright\arraybackslash}m{0.12\textwidth}>{\centering\arraybackslash}m{0.17\textwidth}*{6}{>{\centering\arraybackslash}m{\dimexpr(0.71\textwidth-14\tabcolsep)/6\relax}}@{}}
\toprule
Task & Metrics & \shortstack{Qwen3.5\\4B} & \shortstack{Qwen3.5\\9B} &
\shortstack{InternVL3.5\\-8B} & \shortstack{LLaVA-OV2\\-8B} &
\shortstack{RSCoVLM\\7B} & \shortstack{GeoChat\\7B} \\
\midrule
\rowcolor{black!5}
Det. & GRIT $\uparrow$ & 7.98 & 7.38 & 9.79 & 4.14 & 7.95 & 2.74 \\
Pres. & Acc. $\uparrow$ & 53.54 & 52.68 & 55.57 & 55.10 & 56.48 & 51.48 \\
\rowcolor{black!5}
ML-Cls. & Jaccard $\uparrow$ & 17.37 & 20.63 & 23.66 & 11.27 & 18.48 & 8.56 \\
Cnt. & Acc. $\uparrow$ & 20.38 & 23.28 & 16.98 & 18.85 & 24.44 & 19.97 \\
\rowcolor{black!5}
PPR & Acc. $\uparrow$ & 3.69 & 5.33 & 11.07 & 17.36 & 13.67 & 5.10 \\
SR & Acc. $\uparrow$ & 20.69 & 22.90 & 19.14 & 23.00 & 24.07 & 18.47 \\
\rowcolor{black!5}
CC & Acc. $\uparrow$ & 36.00 & 47.94 & 48.81 & 49.69 & 47.31 & 28.25 \\
VG & Acc@0.25 $\uparrow$ & 5.58 & 6.98 & 8.35 & 5.25 & 6.45 & 2.67 \\
\addlinespace[2pt]
Macro-8 & -- & 20.65 & 23.39 & 24.17 & 23.08 & 24.86 & 17.16 \\
\bottomrule
\end{tabular}

\end{table*}

\section{Evaluation Metrics}
\label{app:evaluation-metrics}
\label{app:caption-metrics}
\label{app:evidence-joint-metrics}

This section defines the Image Captioning, Visual Evidence, and Joint metrics summarized in Sec.~\ref{sec:recommended-evaluation}; their implementation is provided with the project code.

\paragraph{Caption Metrics.}
Two Core metrics evaluate the object facts stated in a caption:

\textit{1) Core Fact F1.} This metric measures the coverage and correctness of category and exact-count facts. For image $i$, let $C_i$ be its set of annotated foreground categories and let $n_i(c)$ be the annotated count of category $c$. Its required Core Facts are
\[
G_i=\{\operatorname{present}(c),\operatorname{count}(c,n_i(c)) : c\in C_i\}.
\]
Let $\widehat G_i$ be the scored claims extracted from the generated caption and $\widehat G_i^{+}\subseteq\widehat G_i$ the claims supported by the annotations. Presence and denial claims are scored within the image's certified category scope; count claims require an explicit exact scene-level quantity. Non-exact quantities, subgroup counts, uncertain claims, and categories outside the certified scope are excluded. Core precision and recall are
\[
P_i=\frac{|\widehat G_i^{+}|}{|\widehat G_i|},\qquad
R_i=\frac{|G_i\cap\widehat G_i^{+}|}{|G_i|},
\]
where an empty denominator gives zero. Let $F_i=2P_iR_i/(P_i+R_i)$ when $P_i+R_i>0$, and $F_i=0$ otherwise. Over $N$ evaluated captions,
\[
\mathrm{Core\ Fact\ F1}=\frac{1}{N}\sum_{i=1}^{N}F_i.
\]

\textit{2) Core Factual Error Rate (Core FER).} This metric measures explicit contradictions at the caption level:
\[
\mathrm{Core\ FER}=\frac{1}{N}\sum_{i=1}^{N}\mathbf{1}\!\left[\widehat G_i\setminus\widehat G_i^{+}\neq\varnothing\right].
\]
Core FER counts each caption containing at least one contradicted claim once, regardless of how many contradictions it contains. Missing required facts reduce recall but do not count as contradictions.

\paragraph{Visual Evidence Metrics.}
Two metrics evaluate the partial and complete correctness of predicted Visual Evidence:

\textit{1) Evidence F1.} This metric gives partial credit for correctly predicted task-required Evidence. For an example $i$ with nonempty ground-truth Evidence, let $n_i^{\mathrm{pred}}$, $n_i^{\mathrm{req}}$, and $n_i^{\mathrm{match}}$ denote the numbers of predicted Evidence objects, task-required Evidence objects, and credited matches, respectively. Matches are determined by task-specific maximum-cardinality one-to-one matching at IoU$\geq0.25$, subject to the category, role, and rank constraints; an annotated alternative can satisfy the same requirement. Evidence precision and recall are
\[
P_i^E=\frac{n_i^{\mathrm{match}}}{n_i^{\mathrm{pred}}},\qquad
R_i^E=\frac{n_i^{\mathrm{match}}}{n_i^{\mathrm{req}}},
\]
with $P_i^E=0$ for an empty prediction. Evidence F1 is the harmonic mean of $P_i^E$ and $R_i^E$, and is zero when both are zero.

\textit{2) Evidence Exact.} Evidence Exact equals one when $n_i^{\mathrm{match}}=n_i^{\mathrm{pred}}=n_i^{\mathrm{req}}$ and any task-specific rank structure is valid, and zero otherwise. It therefore requires all task-required Evidence and no additional predictions.

\paragraph{Joint Metric.}
Joint Accuracy is the proportion of nonempty-Evidence examples with both Answer Exact and Evidence Exact.

\section{Experimental Results}
\label{app:training-implementation}

This section provides the experimental settings and complete result tables for Secs.~\ref{sec:zero-shot-benchmark}--\ref{sec:detector-assisted-evidence}. The principal results appear in those sections, while the tables below give the full task-level breakdown.

\begin{table*}[!t]
\centering
\footnotesize
\setlength{\tabcolsep}{0.5pt}
\renewcommand{\arraystretch}{1.06}
\caption{Answer--Evidence zero-shot results on the SARFACT Test set (\%). A-Exact, E-F1, E-Exact, and Joint report exact Answer, Evidence F1, complete Evidence, and their joint correctness, respectively.}
\label{tab:zero-shot-answer-evidence-full}
\begin{tabular}{@{}>{\raggedright\arraybackslash}m{0.22\textwidth}>{\centering\arraybackslash}m{0.09\textwidth}*{6}{>{\centering\arraybackslash}m{\dimexpr(0.69\textwidth-14\tabcolsep)/6\relax}}@{}}
\toprule
Task & Metric & \shortstack{Qwen3.5\\4B} & \shortstack{Qwen3.5\\9B} & \shortstack{InternVL\\3.5-8B} & \shortstack{LLaVA\\OV-2-8B} & \shortstack{RSCoVLM\\7B} & \shortstack{GeoChat\\7B} \\
\midrule
\rowcolor{black!5}
Object Presence & A-Exact & 2.80 & 13.67 & 17.21 & 12.09 & 25.63 & 51.70 \\
\rowcolor{black!5}
 & E-F1 & 0.86 & 3.74 & 7.92 & 2.26 & 0.03 & 0.47 \\
\rowcolor{black!5}
 & E-Exact & 0.84 & 3.67 & 7.65 & 2.26 & 0.03 & 0.47 \\
\rowcolor{black!5}
 & Joint & 0.84 & 3.67 & 7.65 & 2.26 & 0.03 & 0.00 \\
\addlinespace[2pt]

Multi-label Classification & A-Exact & 10.39 & 12.60 & 23.76 & 17.86 & 18.31 & 2.70 \\

 & E-F1 & 4.20 & 6.09 & 11.45 & 3.14 & 0.03 & 0.00 \\

 & E-Exact & 3.71 & 5.53 & 10.80 & 2.85 & 0.01 & 0.00 \\

 & Joint & 3.71 & 5.53 & 10.80 & 2.85 & 0.01 & 0.00 \\
\addlinespace[2pt]
\rowcolor{black!5}
Object Counting & A-Exact & 5.61 & 8.66 & 7.54 & 8.30 & 8.24 & 2.28 \\
\rowcolor{black!5}
 & E-F1 & 0.90 & 4.80 & 9.79 & 2.48 & 0.04 & 2.08 \\
\rowcolor{black!5}
 & E-Exact & 0.39 & 2.18 & 5.04 & 0.92 & 0.00 & 0.41 \\
\rowcolor{black!5}
 & Joint & 0.39 & 2.18 & 4.96 & 0.92 & 0.00 & 0.00 \\
\addlinespace[2pt]

Point-Prompted Recognition & A-Exact & 12.63 & 7.27 & 17.81 & 21.31 & 20.45 & 0.04 \\

 & E-F1 & 1.90 & 2.65 & 2.61 & 0.97 & 0.00 & 0.00 \\

 & E-Exact & 1.90 & 2.65 & 2.61 & 0.97 & 0.00 & 0.00 \\

 & Joint & 1.90 & 2.65 & 2.61 & 0.97 & 0.00 & 0.00 \\
\addlinespace[2pt]
\rowcolor{black!5}
Spatial Relation & A-Exact & 24.64 & 26.36 & 24.06 & 26.56 & 22.14 & 13.97 \\
\rowcolor{black!5}
 & E-F1 & 4.61 & 5.09 & 6.08 & 3.36 & 0.01 & 0.00 \\
\rowcolor{black!5}
 & E-Exact & 2.13 & 2.41 & 3.50 & 1.09 & 0.00 & 0.00 \\
\rowcolor{black!5}
 & Joint & 1.27 & 1.41 & 1.57 & 0.69 & 0.00 & 0.00 \\
\addlinespace[2pt]

Count Comparison & A-Exact & 33.88 & 32.38 & 37.69 & 34.62 & 11.25 & 0.75 \\

 & E-F1 & 1.68 & 2.99 & 1.65 & 0.69 & 0.00 & 0.00 \\

 & E-Exact & 0.00 & 0.00 & 0.00 & 0.00 & 0.00 & 0.00 \\

 & Joint & 0.00 & 0.00 & 0.00 & 0.00 & 0.00 & 0.00 \\
\addlinespace[2pt]
\rowcolor{black!5}
Visual Grounding & A-Exact & 5.03 & 7.22 & 7.12 & 4.52 & 0.05 & 0.02 \\
\rowcolor{black!5}
 & E-F1 & 1.96 & 5.58 & 3.19 & 0.50 & 0.00 & 0.00 \\
\rowcolor{black!5}
 & E-Exact & 0.13 & 1.73 & 0.38 & 0.00 & 0.00 & 0.00 \\
\rowcolor{black!5}
 & Joint & 0.12 & 1.70 & 0.37 & 0.00 & 0.00 & 0.00 \\
\bottomrule
\end{tabular}

\end{table*}

\subsection{Zero-shot Answers and Visual Evidence}
\label{app:zero-shot-inference}

Answer-only (AO) and Answer--Evidence (AE) inference use the same task query and greedy decoding; only the requested output contract differs. AO retains each task's native Answer format. AE uses compact JSON with separate \texttt{answer} and \texttt{evidence} fields. Evidence boxes follow \([x_{\min},y_{\min},x_{\max},y_{\max}]\) in an image-normalized 0--1000 coordinate system and include task-specific roles or ranks when required.

Tables~\ref{tab:zero-shot-structured-full} and~\ref{tab:zero-shot-answer-evidence-full} report the complete Answer-only and Answer--Evidence results, respectively. The evaluator accepts recoverable formatting deviations to reduce parsing-related scoring errors. For examples with exact Answers and nonempty ground-truth Evidence, the five exhaustive outcomes are defined as follows: \textit{Invalid}, the output cannot be parsed into task-compatible Evidence; \textit{Empty}, the parsed output contains no Evidence box; \textit{No match}, it contains boxes but none matches a required Evidence unit; \textit{Partial}, at least one required unit matches but the prediction is incomplete, contains extra boxes, or has invalid role/rank assignments; and \textit{Exact}, all and only the required units match, with valid role/rank assignments where applicable. Incorrect object support is the dominant remaining error. Among these examples from the four general-purpose VLMs, 49.7--79.4\% produce valid boxes with no required-object match, 0.7--23.2\% contain invalid Evidence, and only 7.6--26.9\% provide exact Evidence.

\subsection{Learning Task Answers and Direct Evidence}
\label{app:direct-generation-training}

The paired AO and direct-AE runs compare Answer-only and Answer--Evidence supervision under a matched training recipe. Each run trains one shared nine-task Qwen3.5-4B LoRA adapter from the same initialization and training pool, using the same fixed task-balanced schedule and optimization settings. Direct-AE additionally supervises Visual Evidence for the seven applicable tasks.

\noindent\textbf{Shared training configuration.}
The paired runs use identical optimization, sampling, and input processing:
\begin{enumerate}[label=\arabic*),leftmargin=1.4em,itemsep=2pt,topsep=2pt]
  \item \textit{Optimization.} Only language-side LoRA parameters are optimized; the visual encoder, visual merger, embeddings, and output head remain frozen. The LoRA configuration uses rank 64, alpha 128, and dropout 0.05, resulting in approximately 57.5M trainable parameters. Both runs use the same seed, BF16 precision, an effective batch size of 32, and AdamW with zero weight decay and gradient clipping at norm 1.0. The learning rate increases linearly to \(10^{-4}\) over the first 500 updates and remains fixed thereafter.
  \item \textit{Inputs and sampling.} A fixed schedule cycles uniformly across tasks and, within each task, across image groups; multiple records from the same image group are used cyclically. The Qwen image processor dynamically resizes images to approximately preserve aspect ratio while constraining the total pixel count to \(224^2\)--\(1024^2\); the maximum sequence length is 16,384. Box and point coordinates are normalized over the complete image before model preprocessing. Boxes retain four decimal places, whereas Point-Prompted Recognition uses integer coordinates on the same 0--1000 grid.
\end{enumerate}

\noindent\textbf{Objectives.}
AO applies autoregressive cross-entropy to Answer tokens. Direct-AE computes separate token-level means for Answer and Evidence and weights them equally. Object Detection and Image Captioning have no separate Evidence target; Captioning uses the accepted reference captions as Answer targets. Box coordinates are learned through next-token prediction without an auxiliary localization head.

The resulting Answer and Joint performance is reported in Figs.~\ref{fig:task-performance} and~\ref{fig:zero-shot-ae-fixed}.

\subsection{Detector-assisted Evidence Selection}
\label{app:detector-assisted-implementation}

The three detector-assisted settings use the same trained detector and differ in how its proposals are converted into query-dependent Evidence. Detector Oracle measures whether complete Evidence is recoverable from the proposals. AO-SFT+Rules attaches fixed-rule selections to AO-SFT Answers, whereas the Learned Selector jointly predicts Answers and selects proposal IDs.

\noindent\textbf{Detector proposals.}
All settings use a nine-class DenoDet V2 detector~\citep{ni2026denodetv2}. The detector is initialized only from ImageNet ResNet-50 weights and trained on the \datasetname{} Train object pool for 16 epochs at \(1024\times1024\) resolution. SGD uses learning rate 0.01, momentum 0.9, weight decay \(10^{-4}\), batch size 8, and random flipping with probability 0.5. The schedule applies a 500-update linear warmup from one third of the base rate and multiplies the learning rate by 0.1 after epochs 8, 11, and 14.

Proposal settings are fixed on Validation before Test evaluation. AO-SFT+Rules uses a confidence threshold of 0.25, selected by Macro Evidence Exact over the seven Evidence-bearing tasks. Detector Oracle and the Learned Selector retain at most 100 proposals per image with scores above 0.05.

\noindent\textbf{Detector Oracle.}
For each example, the Oracle finds the one-to-one assignment that covers the largest number of ground-truth Evidence objects with detector proposals at IoU$\geq0.25$. Category agreement is required when specified by the task. The selected proposals inherit the required roles or ranks, and Evidence Exact requires every required object to be covered. Ground truth is used only for this matching; no Task Answer is predicted.

\noindent\textbf{AO-SFT+Rules.}
This setting keeps each AO-SFT Answer unchanged and selects Evidence from the detector proposals using the following task-specific rules:
\begin{enumerate}[label=\arabic*),leftmargin=1.4em,itemsep=2pt,topsep=2pt]
  \item Presence retains the highest-confidence proposal of the queried category; Classification retains the highest-confidence proposal for each detected category.
  \item Counting retains all proposals of the queried category; Count Comparison retains all proposals for both queried categories and assigns their first/second roles.
  \item Point-Prompted Recognition retains the highest-confidence proposal containing the query point.
  \item Spatial Relation parses the query into subject and reference descriptions and selects each endpoint from proposals of the named category. A bare category uses the highest-confidence proposal; directional and ordinal descriptions order proposals by the corresponding HBB edge, size descriptions by HBB area, and nearest/farthest descriptions by HBB-center distance to the highest-confidence proposal of the anchor category. The selected boxes are assigned their subject and reference roles.
  \item Visual Grounding uses the same edge-, area-, and distance-based orderings to select the target and, when required, its ordered predecessors, runner-up competitor, or anchor.
\end{enumerate}

\noindent\textbf{Learned Selector.}
The Learned Selector replaces fixed rules with learned, query-conditioned prediction of the Task Answer and Evidence proposal IDs. Its design and training are summarized as follows:
\begin{enumerate}[label=\arabic*),leftmargin=1.4em,itemsep=2pt,topsep=2pt]
  \item \textit{Proposal input.} Qwen3.5-4B receives the image, query, and retained proposals. Classification and Point-Prompted Recognition admit all nine detector classes; the other tasks retain the classes named by the query. Detector confidence is used only to form the retained proposal set and is not provided to the model. Proposal IDs are shuffled so that their order does not expose confidence rank.
  \item \textit{Appearance extraction.} Appearance is obtained by \(3\times3\) RoIAlign average pooling with sampling ratio 2 over the frozen visual backbone's final 1,024-dimensional patch features.
\end{enumerate}
\begin{enumerate}[label=\arabic*),start=3,leftmargin=1.4em,itemsep=2pt,topsep=0pt]
  \item \textit{Proposal encoding and output.} LayerNorm and a two-layer MLP project the appearance features to the language-model dimension. Normalized \((x_1,y_1,x_2,y_2,x_c,y_c,w,h)\) geometry is encoded by a two-layer MLP, and category uses a learned embedding. The normalized sum of appearance, geometry, and category replaces the proposal token. The model generates the Task Answer and selects proposal IDs as Evidence, adding roles or ranks when required; proposal coordinates and categories remain fixed.
  \item \textit{Training and supervision.} Training follows a fixed task-balanced schedule over the seven tasks. Only the language-side LoRA weights and region encoder are optimized; the visual backbone remains frozen. The selector uses the same LoRA configuration, image-area range, and maximum sequence length as direct-AE. AdamW uses learning rate \(10^{-4}\), effective batch size 32, and 600 warmup updates followed by cosine decay to 0.1 of the initial rate at step 20,000. Answer and Evidence token losses receive equal weight. Evidence loss is applied only when the retained proposals contain all required Evidence, which covers 78.85\% of the Train records; Answer supervision is retained for all records.
\end{enumerate}

\clearpage
\label{report:references-start}
{\small
\bibliographystyle{ieeenat_fullname}
\bibliography{refs}
}
\end{document}